\documentclass[11pt]{article}

\usepackage[T1]{fontenc}
\usepackage[utf8]{inputenc}
\usepackage{lmodern}
\usepackage[a4paper,margin=2.5cm]{geometry}
\usepackage{amsmath,amssymb,amsthm}
\usepackage{mathtools}
\usepackage{booktabs}
\usepackage{multirow}
\usepackage{array}
\usepackage{enumitem}
\usepackage{microtype}
\usepackage{xcolor}
\usepackage{graphicx}
\usepackage{tikz}
\usetikzlibrary{arrows.meta,positioning,fit,calc}
\usepackage{algorithm}
\usepackage{algpseudocode}
\usepackage[numbers,sort&compress]{natbib}
\usepackage[colorlinks=true,linkcolor=blue!50!black,citecolor=blue!50!black,urlcolor=blue!50!black]{hyperref}
\usepackage[capitalise,nameinlink]{cleveref}

\newtheorem{theorem}{Theorem}
\newtheorem{lemma}{Lemma}
\newtheorem{proposition}{Proposition}
\newtheorem{corollary}{Corollary}
\theoremstyle{definition}
\newtheorem{definition}{Definition}
\newtheorem{assumption}{Assumption}
\theoremstyle{remark}
\newtheorem{remark}{Remark}

\crefname{assumption}{Assumption}{Assumptions}

\newcommand{\C}{\mathcal{C}}
\newcommand{\Rr}{\mathcal{R}}
\newcommand{\Rinc}{\mathcal{R}_{\mathrm{inc}}}
\newcommand{\Radj}{\mathcal{R}_{\mathrm{adj}}}
\newcommand{\Rsep}{\mathcal{R}_{\mathrm{sep}}}
\newcommand{\Rord}{\mathcal{R}_{\mathrm{ord}}}
\newcommand{\Rh}{\mathcal{R}^{\mathrm{h}}}
\newcommand{\Rs}{\mathcal{R}^{\mathrm{s}}}
\newcommand{\LA}{\mathcal{L}_A}
\newcommand{\U}{\mathcal{U}}
\newcommand{\Z}{\mathcal{Z}}
\newcommand{\W}{\mathcal{W}}
\newcommand{\E}{\mathcal{E}}
\newcommand{\Om}{\Omega}
\newcommand{\Orel}{\Omega_{\mathrm{rel}}}
\newcommand{\Scc}{\mathcal{S}}
\newcommand{\Ncc}{N_{\mathrm{cc}}}
\newcommand{\Ncav}{N_{\mathrm{cav}}}
\newcommand{\Ntun}{N_{\mathrm{tun}}}
\newcommand{\EOG}{E_{\mathrm{OG}}}
\newcommand{\Epair}{E_{\mathrm{pair}}}
\newcommand{\Elb}{E_{\mathrm{lb}}}
\newcommand{\Eloc}{E_{\mathrm{loc}}}
\newcommand{\Enl}{E_{\mathrm{nl}}}
\newcommand{\grel}{g_{\mathrm{rel}}}
\newcommand{\pr}{\operatorname{pr}}
\newcommand{\one}{\mathbf{1}}
\DeclareMathOperator*{\argmin}{arg\,min}

\title{Anatomical relation graphs and certified relaxation\\ for structure-consistent multi-class segmentation\\ of tomographic images}
\author{Petr A. Pylov\\[2pt]
\small T.\,F.~Gorbachev Kuzbass State Technical University, Kemerovo, Russia\\
\small \href{mailto:gedrosten@mail.ru}{gedrosten@mail.ru}\quad ORCID \href{https://orcid.org/0000-0003-3214-6592}{0000-0003-3214-6592}}
\date{}

\begin{document}
\maketitle

\begin{abstract}
Segmentations of CT and MRI used for volumetry and patient-specific modelling must respect relations between anatomical structures (inclusion, adjacency, separation, order) and topological requirements (connectivity, no cavities or tunnels). Deep networks reach high average overlap but still produce anatomically impossible results in a noticeable share of cases, while classical graph and variational models express only some of these relations. We present an operator--graph framework that makes such requirements part of the problem. An anatomical relation graph with four relation types and a hardness flag reduces hard inclusion and separation to forbidden class contacts; topological requirements are admissible values of digital Betti numbers of class masks and their nested unions. The resulting class $\LA$ of admissible labelings has a linear-time membership test and a local criterion, based on multi-class simple points, for label changes that keep a labeling in $\LA$. A relaxation method minimises an operator--graph energy on $\LA$; we prove invariance of $\LA$, monotone descent, finite termination, stationarity and stability under perturbations of the membership field. A lower bound from a dual LP relaxation with infinite penalties is valid on $\LA$ and certifies the distance to the global optimum. We also give an exact multilevel coarsening, an eight-colour parallel scheme whose output is bitwise independent of the number of threads, and a hybrid model coupling a network with a contractive differentiable relaxation layer and the discrete method. Experiments on open data (ACDC, M\&Ms-1, MM-WHS, KiTS21, phantoms) confirm the guarantees in every test volume. On 344 M\&Ms-1 frames the hybrid model reduced the share of results violating hard constraints from 7.0\% (network) and 3.2\% (largest-component post-processing) to 0.3\% at unchanged Dice.
\end{abstract}


\section{Introduction}
\label{sec:intro}

Volumes of the cardiac chambers, the left-ventricular ejection fraction, kidney and tumour volumes and retinal layer thicknesses are computed from segmentations of tomographic images, that is, from voxel-wise assignments of anatomical classes. The objects behind these measurements consist of several components: the left-ventricular (LV) cavity lies inside the myocardium, the right ventricle (RV) must not touch the LV cavity, tumours and cysts lie inside the kidney, and retinal layers follow one another in a fixed order. When a segmentation breaks such relations (a gap in the myocardium, a contact between the LV and RV cavities, a stray island of a class), it becomes unusable for volumetry and mesh generation, even if its average overlap with the reference is high~\cite{bernard2018acdc,maierhein2024metrics}.

Convolutional networks~\cite{ronneberger2015unet,isensee2021nnunet} and foundation models~\cite{kirillov2023sam,ma2024medsam,wasserthal2023totalseg} dominate automatic segmentation today. Their accuracy degrades under changes of scanner, protocol and population~\cite{campello2021mms}, they can output anatomically impossible results~\cite{oktay2018acnn,painchaud2020strong,larrazabal2020postdae}, and, without special care, they are not reproducible across runs and hardware~\cite{renard2020variability}. Topology-aware losses~\cite{hu2019topoloss,clough2022topoloss,shit2021cldice,gupta2022topointeractions} and learned plausibility priors~\cite{oktay2018acnn,larrazabal2020postdae} reduce the frequency of such errors but do not exclude them. Classical graph and variational models~\cite{boykov2001interactive,boykov2001fast,grady2006rw,krahenbuhl2011crf,chambolle2012convex,lellmann2011continuous} are deterministic and some are globally optimal, but each handles only part of the relations: inclusion and exclusion of regions~\cite{delong2009multiregion}, ordering of surfaces or labels~\cite{li2006optimalsurface,strekalovskiy2011ordering}, or the topology of a single object~\cite{han2003topology,segonne2008genus,zeng2008topologycuts}.

In this paper all four relation types for any number of classes, together with constraints on connected components, cavities and tunnels, are made part of the problem definition, and the numerical method comes with proofs of its properties. It generalises the three-class operator--graph model and relaxation method that the author developed for the cardiac ventricles in CT~\cite{pylov2026ispras,pylov2026nsu}. The main contributions are as follows.
\begin{enumerate}[leftmargin=*,itemsep=2pt]
\item \emph{Anatomical relation graph.} Inclusion with admissible exits, adjacency, separation and ordering are defined through class contacts on the lattice, each with a hardness flag; hard inclusion and separation reduce to a set of forbidden class pairs, and necessary consistency conditions of a graph can be checked before any data are processed (\cref{sec:graph}).
\item \emph{Admissible class.} Topological requirements are expressed as admissible values of the numbers of components, cavities and tunnels of class masks and nested unions; membership in the resulting class $\LA$ is checked in linear time, and a multi-class generalisation of simple points gives a local test for label changes that preserve membership (\cref{sec:topology}).
\item \emph{Certified relaxation.} A multi-class relaxation method minimises an operator--graph energy over $\LA$; we prove invariance of $\LA$, monotone decrease, finite termination with an explicit bound, stationarity and stability of the result, and we construct a lower bound on the optimum from a dual LP relaxation that remains valid for $\LA$ (\cref{sec:method}).
\item \emph{Exact multilevel and deterministic parallel schemes.} Block aggregation of costs and weights makes the coarse problem coincide with the fine one on block-constant labelings, so that admissibility is checked on the coarse level without approximation; an eight-colour parallel scheme reproduces the sequential method bit for bit for any number of threads (\cref{sec:ml,sec:par}).
\item \emph{Hybrid model.} A contractive, differentiable continuous form of the relaxation is used as a network layer, followed by the discrete method, which restores the guarantees at inference time (\cref{sec:hybrid}).
\end{enumerate}
\Cref{sec:exp} reports experiments on open data that check the statements of the theorems and evaluate the hybrid model on ACDC~\cite{bernard2018acdc} and M\&Ms-1~\cite{campello2021mms}. Detailed proofs and further experiments, in Russian, appear in the companion papers~\cite{pylov_cn_graph,pylov_injoit_func,pylov_nsu_conv,pylov_vmip_dual,pylov_vmip_ml,pylov_ispras_hybrid}; this paper is a self-contained English account of the framework with proofs of the central statements.

\section{Related work}
\label{sec:related}

\paragraph{Graph and variational segmentation.} Markov random field formulations~\cite{geman1984gibbs} and relaxation labelling~\cite{rosenfeld1976relaxation} led to exact binary minimisation by minimum cuts~\cite{greig1989exact,kolmogorov2004what}, interactive graph cuts~\cite{boykov2001interactive}, move-making algorithms for multi-label energies~\cite{boykov2001fast}, random walkers~\cite{grady2006rw} and dense CRFs~\cite{krahenbuhl2011crf}; a systematic comparison is given in~\cite{kappes2015comparative}. Convex relaxations of multi-label problems~\cite{chambolle2012convex,lellmann2011continuous} provide global bounds, but rounding generally destroys admissibility of the labeling. Our functional contains a threshold model, a Potts model with Gaussian edge weights (including the Boykov--Jolly model on the 6-neighbourhood), a CRF with a single Gaussian kernel on the 26-neighbourhood and, in its continuous form, the random walker as special cases~\cite{pylov_injoit_func}; fully connected CRFs are not covered.

\paragraph{Relations between structures and topology.} Delong and Boykov~\cite{delong2009multiregion} encode containment and exclusion of regions as submodular interactions solvable by graph cuts; Li et al.~\cite{li2006optimalsurface} and Garvin et al.~\cite{garvin2009oct} segment ordered surfaces optimally; Strekalovskiy and Cremers~\cite{strekalovskiy2011ordering} impose generalised ordering constraints on labels; Gupta et al.~\cite{gupta2022topointeractions} learn topological interactions between classes. Digital topology~\cite{kong1989digital} and the characterisation of simple points~\cite{bertrand1994simple} underlie topology-preserving level sets~\cite{han2003topology,segonne2008genus}, topology cuts~\cite{zeng2008topologycuts} and multi-object topology-preserving tissue classification~\cite{bazin2007toads}. Topological losses~\cite{hu2019topoloss,clough2022topoloss,shit2021cldice} and anatomically constrained networks~\cite{oktay2018acnn,painchaud2020strong,larrazabal2020postdae} act through training or post-processing and give no guarantee for an individual result. Our approach differs in that all four relation types, with exits through anatomical openings and with hardness flags, and constraints on components, cavities and tunnels of masks \emph{and} of nested unions are combined in one admissible class for an arbitrary number of classes, and in that the optimiser never leaves this class.

\paragraph{Dual bounds, multilevel and parallel schemes.} Our lower bound is the standard local-polytope relaxation of a pairwise energy~\cite{werner2007lp} maximised by block-coordinate ascent in the spirit of~\cite{kolmogorov2006trws,globerson2007mplp}; the new element is the treatment of hard relations as infinite penalties, which keeps the bound valid for $\LA$ although the non-pairwise constraints are dropped. Banded multilevel graph cuts~\cite{lombaert2005banded} and uncertainty-driven multiscale optimisation~\cite{kohli2010multiscale} accelerate minimisation by working on coarse grids; our coarsening is exact on block-constant labelings, including topological descriptors. Colouring-based parallelisation is common in Gibbs sampling~\cite{gonzalez2011parallelgibbs}; we use it to obtain bitwise reproducibility.

\paragraph{Inference layers.} Mean-field CRFs as recurrent layers~\cite{zheng2015crfrnn}, optimisation layers~\cite{amos2017optnet} and equilibrium models~\cite{bai2019deq} differentiate through an inference procedure. Our layer is a fixed-point iteration with a symmetric operator built from the relation graph, for which contraction is enforced by a projection after each training step.

\section{Operator--graph model}
\label{sec:model}

\subsection{Lattice, membership field and neighbourhood graph}

A tomographic volume $I$ is given on a lattice with voxel spacings $\delta_1,\delta_2,\delta_3$ (mm). Segmentation is performed in a box-shaped region of interest $\Om$ with $N=|\Om|$ voxels; $\nu(i)\in\mathbb{Z}^3$ is the index vector of voxel $i$ and $x_i$ its physical position. The classes are $\C=\{0,1,\dots,K-1\}$, class $0$ being the background. A labeling is a map $u:\Om\to\C$; $\U$ is the set of labelings and $M_k=\{i:u_i=k\}$ the mask of class $k$. The offset sets
\[
\Scc_{26}=\{-1,0,1\}^3\setminus\{0\},\qquad \Scc_6=\{s\in\Scc_{26}:|s_1|+|s_2|+|s_3|=1\}
\]
define 26- and 6-neighbourhoods.

A \emph{membership operator} maps the volume to a field $P=(P_i^k)$ with $P_i\in\Delta_K$, the probability simplex; in the classical model $P$ is a softmax of hand-crafted intensity and position features, in the hybrid model of \cref{sec:hybrid} it is the output of a network. The uncertainty field is $U_i=1-\max_k P_i^k$. The neighbourhood graph $\E_\rho$ contains the unordered pairs $\{i,j\}$ with $\nu(j)-\nu(i)\in\Scc_{26}$ and physical distance $d_{ij}=\|x_i-x_j\|\le\rho$. With $\Delta I_{ij}=|I_i-I_j|$ and mean gradient magnitude $\bar g_{ij}$, the base and class-oriented edge weights are
\begin{equation}\label{eq:weights}
\omega_{ij}^{(b)}=\exp\Bigl(-\tfrac{d_{ij}^2}{2\sigma_d^2}-\tfrac{\Delta I_{ij}^2}{2\sigma_I^2}-\tfrac{\bar g_{ij}^2}{2\sigma_g^2}\Bigr),\qquad
\omega_{ij}^{k}=\frac{\omega_{ij}^{(b)}}{1+\mu_U}\exp\Bigl(-\tfrac{(P_i^k-P_j^k)^2}{2\sigma_{P,k}^2}\Bigr)\bigl(1+\mu_U\bar U_{ij}\bigr),
\end{equation}
where $\bar U_{ij}=(U_i+U_j)/2$, and $\bar\omega_{ij}^{kl}=(\omega_{ij}^k+\omega_{ij}^l)/2$. The weights are positive and Lipschitz in $P$ with an explicit constant, which is used in the stability results below. The tuple $(P,U,\E_\rho,\omega^{(b)},\{\omega^k\})$ is called the \emph{operator representation} of the volume.

\subsection{Anatomical relation graph}
\label{sec:graph}

For classes $k\neq l$ and connectivity $c\in\{6,26\}$, the \emph{number of contacts}
\begin{equation}\label{eq:contacts}
\gamma^c_{kl}(u)=\bigl|\{(i,j)\in\Om\times\Om:\ \nu(j)-\nu(i)\in\Scc_c,\ u_i=k,\ u_j=l\}\bigr|
\end{equation}
counts the $c$-adjacent voxel pairs with labels $k$ and $l$; for sets of classes $\mathcal{A},\mathcal{B}$ we write $\gamma^c_{\mathcal{AB}}=\sum_{a\in\mathcal A}\sum_{b\in\mathcal B,b\ne a}\gamma^c_{ab}$. Pairs with a voxel outside $\Om$ are not counted: touching the border of the region of interest is not a contact. This matters for tubular structures cut by the field of view.

\begin{definition}[Anatomical relation graph]\label{def:graph}
An \emph{anatomical relation graph} is a pair $G_A=(\C,\Rr)$ with $\Rr=\Rinc\cup\Radj\cup\Rsep\cup\Rord$, where $\Rinc$ and $\Rord$ consist of ordered pairs $(k,l)$, $k\ne l$ ($k$ contains $l$; $k$ precedes $l$ along a fixed lattice direction $e_A$), and $\Radj,\Rsep$ consist of unordered pairs $\{k,l\}$ (mandatory adjacency; separation). The set $\Rr$ is split into hard and soft relations, $\Rr=\Rh\cup\Rs$. The background does not take part in inclusion, and $(\C,\Rord)$ is acyclic. Each $(k,l)\in\Rinc$ carries a set of \emph{admissible exits} $\W_{kl}\subseteq\C\setminus\C_k^+$, the classes that the inner structure may touch through openings of the outer one (valve planes, vessel ostia).
\end{definition}

With the transitive closure $\Rinc^+$, the classes nested in $k$ and the \emph{accumulated region} of $k$ are
\begin{equation}\label{eq:accum}
\C_k^+=\{k\}\cup\{l:(k,l)\in\Rinc^+\},\qquad M_k^+=\textstyle\bigcup_{l\in\C_k^+}M_l .
\end{equation}
Let $\ell(i)$ denote the lattice line through $i$ parallel to $e_A$ (an A-scan in OCT) and $\nu_A(i)$ the coordinate along it.

\begin{definition}[Satisfaction of relations]\label{def:satisfy}
A labeling $u$ satisfies
\begin{itemize}[leftmargin=*,itemsep=1pt]
\item inclusion $(k,l)\in\Rinc$ if $\gamma^{26}_{\C_l^+,\ \C\setminus(\C_k^+\cup\W_{kl})}(u)=0$;
\item adjacency $\{k,l\}\in\Radj$ if $M_k\ne\varnothing$ and $M_l\ne\varnothing$ imply $\gamma^6_{kl}(u)>0$;
\item separation $\{k,l\}\in\Rsep$ if $\gamma^{26}_{kl}(u)=0$;
\item order $(k,l)\in\Rord^+$ if there are no $i$ and $j\in\ell(i)$ with $\nu_A(j)<\nu_A(i)$, $u_j=l$, $u_i=k$.
\end{itemize}
\end{definition}

Prohibitions (inclusion, separation) are checked on the 26-neighbourhood and mandatory adjacency on the 6-neighbourhood; since $\gamma^6_{kl}\le\gamma^{26}_{kl}$, this is the strictest combination, and it is consistent with the 26/6 pair of connectivities used for topology below. Separation means that the masks have no common boundary, not merely that they are disjoint. For each relation $r$ a violation measure $\chi_r(u)\ge0$ is defined (the left-hand sides above, the indicator of a missing contact for adjacency, and the number of out-of-order voxels for order), with $\chi_r(u)=0$ iff $u$ satisfies $r$; all measures are computed in $O(|\Scc_{26}|N+KN+|\Rr|K^2+K^3)$ operations.

\begin{lemma}[Forbidden pairs]\label{lem:forbidden}
Let $(k,l)\in\Rinc$. The inclusion is satisfied iff $\gamma^{26}_{ab}(u)=0$ for all $a\in\C_l^+$ and $b\in\C\setminus(\C_k^+\cup\W_{kl})$. Consequently $u$ satisfies all hard inclusions and separations iff $\gamma^{26}_{ab}(u)=0$ for every pair in
\[
\Z=\{(a,b),(b,a):\ (k,l)\in\Rinc^{\mathrm h},\ a\in\C_l^+,\ b\notin\C_k^+\cup\W_{kl}\}\cup\{(k,l),(l,k):\ \{k,l\}\in\Rsep^{\mathrm h}\}.
\]
If $\Rord^+$ is a total strict order on $\C$, all order relations hold iff labels are non-decreasing in this order between consecutive voxels of every line $\ell(i)$.
\end{lemma}

Hard inclusion and separation are therefore pairwise constraints on the edges of the 26-neighbourhood, which is what allows them to enter a dual relaxation as infinite penalties (\cref{sec:dual}).

\begin{theorem}[Necessary consistency conditions]\label{thm:consistency}
Let $u$ satisfy $G_A$ and let all masks be non-empty. Then: (a) if all exit sets are empty, $(\C,\Rinc)$ is acyclic; (b) $\Radj\cap\Rsep=\varnothing$; (c) if $(k,l)\in\Rinc$, $a\in\C_l^+$ and $b\notin\C_k^+\cup\W_{kl}$, then $\{a,b\}\notin\Radj$; (d) under empty exit sets inside $\C_k^+$, inclusion $k\supset l$ together with separation $\{k,l\}$ requires an intermediate class, $\C_k^+\setminus(\C_l^+\cup\{k\})\ne\varnothing$.
\end{theorem}

\begin{proof}[Proof sketch]
The box $\Om$ is 6-connected. (a) On a cycle of $\Rinc$ all classes share one accumulated set $\mathcal T\not\ni0$; a 6-path from $M_l$ to the non-empty background mask contains a contact between $\mathcal T$ and its complement, which violates inclusion. (b) Adjacency gives $\gamma^6_{kl}>0$, hence $\gamma^{26}_{kl}>0$. (c) follows from \cref{lem:forbidden} in the same way. (d) If $\C_k^+=\C_l^+\cup\{k\}$, a 6-path from $M_l$ to $M_0$ leaves $M_l^+$ through a voxel of $M_k$, and the last voxel before it gives a contact of $k$ with $l$ or with a class nested in $l$; both contradict the assumptions.
\end{proof}

The conditions are checked on the description of the graph in $O(K^3)$ time; a description that violates them is rejected before any image is processed. For three classes (background, LV, RV) with one soft separation the graph reduces to the model of~\cite{pylov2026ispras}.

\subsection{Topological constraints and the admissible class}
\label{sec:topology}

Components of a set $X\subseteq\Om$ are taken with respect to $\Scc_{26}$ and components of its complement with respect to $\Scc_6$. Let $\partial\Om$ be the layer of voxels of $\Om$ that have a 6-neighbour outside $\Om$, $\Ncc(X)$ the number of 26-components of $X$,
\begin{equation}\label{eq:descriptors}
\begin{gathered}
\Ncav(X)=\bigl|\{Z:\ Z\text{ a 6-component of }\Om\setminus X,\ Z\cap\partial\Om=\varnothing\}\bigr|,\\
\Ntun(X)=\Ncc(X)+\Ncav(X)-\Xi(X),
\end{gathered}
\end{equation}
where $\Xi(X)$ is the Euler characteristic of the union of closed unit cubes centred at the voxels of $X$. A component of the complement that touches $\partial\Om$ is not a cavity.

\begin{proposition}\label{prop:betti}
If voxels outside $\Om$ are assigned to the complement of $X$, then $\Ncc(X)$, $\Ntun(X)$ and $\Ncav(X)$ are the Betti numbers $b_0,b_1,b_2$ of the union of cubes. All three descriptors of all masks $M_k$ and accumulated regions $M_k^+$ are computed in $O(K|\Scc_{26}|N)$ operations.
\end{proposition}

This follows from the classical correspondence between the 26/6 digital topology and the cubical complex~\cite{kong1989digital} and the Euler--Poincar\'e relation. Cutting an object by the border of $\Om$ creates no cavities (every 6-neighbour of a cavity of $X$ lies in the cavity or in the full object), so the constraint $\Ncav=0$ is also correct for structures cut by the field of view; cutting may create tunnels, which is why tunnel constraints are imposed only on sets that do not touch $\partial\Om$.

\begin{definition}[Admissible class]\label{def:LA}
A \emph{topological constraint} of class $k\ne0$ consists of admissible sets $\mathcal I_k^{*},\mathcal I_k^{*,+}\subseteq\mathbb Z_{\ge0}$ for $*\in\{\mathrm{cc},\mathrm{cav},\mathrm{tun}\}$; it is satisfied if $N_*(M_k)\in\mathcal I_k^*$ and $N_*(M_k^+)\in\mathcal I_k^{*,+}$. The class of \emph{topologically admissible labelings} is
\begin{equation}\label{eq:LA}
\LA=\bigl\{u\in\U:\ \chi_r(u)=0\ \text{for all } r\in\Rh;\ \text{all topological constraints hold}\bigr\},
\end{equation}
where hard order relations are taken over their transitive closure.
\end{definition}

A mandatory structure has $\mathcal I^{\mathrm{cc}}_k=\{1\}$; an optional one (tumour, cyst, thrombus) has $\{0,1,\dots,n_k^{\max}\}$. For retinal layers, constraints on presence of a layer in every A-scan and on boundary shifts between neighbouring A-scans can be added to $\LA$~\cite{pylov_cn_graph,sw_oct}; we omit them here. Membership in $\LA$ is checked in $O(K|\Scc_{26}|N+|\Rr|K^2+K^3)$ operations. Inclusion without exits interacts with cavities: if $(k,l)\in\Rinc$ has $\W_{kl}=\varnothing$ and $M_l^+$ does not touch $\partial\Om$, then $M_l^+$ is a union of cavities of $M_k^+\setminus M_l^+$. Hence a hard inclusion without exits combined with $\mathcal I^{\mathrm{cav}}_k=\{0\}$ forces the inner structure to touch the border of $\Om$ or to vanish; graph descriptions with this combination are rejected. For the heart the exit sets are non-empty: the LV touches the left atrium through the mitral valve.

\paragraph{Multi-class simple points.} Let $T_{26}(i,Y)$ be the number of 26-components of $Y\cap(\nu(i)+\Scc_{26})$ and $\bar T_6(i,Y)$ the number of 6-components of $(\nu(i)+\Scc_{18})\setminus Y$ that contain a 6-neighbour of $i$, where $\Scc_{18}=\{s\in\Scc_{26}:|s_1|+|s_2|+|s_3|\le2\}$. Voxel $i$ is a \emph{simple point} of $X$ if $T_{26}(i,X\setminus\{i\})=\bar T_6(i,X\setminus\{i\})=1$~\cite{bertrand1994simple}; adding or removing a simple point does not change $\Ncc,\Ncav,\Ntun$. When the label of $i$ changes from $a$ to $b$, the masks and accumulated regions that change form the family
\begin{equation}\label{eq:affected}
\mathcal X_{ab}=\bigl(\{M_a,M_b\}\cup\{M_k^+:\ k\ne0,\ |\{a,b\}\cap\C_k^+|=1\}\bigr)\setminus\{M_0\}.
\end{equation}
We call $i$ a \emph{simple point of the multi-class labeling} for the change $a\to b$ if it is a simple point of every set in $\mathcal X_{ab}$.

\begin{theorem}[Local admissibility criterion]\label{thm:local}
Let $u\in\LA$, $a=u_i$, $b\ne a$, and let $u'$ differ from $u$ only by $u'_i=b$. Suppose that (a) $i$ is a multi-class simple point for $a\to b$; (b) $(b,u_j)\notin\Z$ for every 26-neighbour $j$ of $i$ in $\Om$; (c) if hard order relations are present, their closure is a total order and $u'$ satisfies the pairwise order condition of \cref{lem:forbidden} on the two neighbours of $i$ along $e_A$; (d) $u'$ satisfies every hard adjacency. Then $u'\in\LA$.
\end{theorem}

\begin{proof}
Sets outside $\mathcal X_{ab}$ do not change, and every set in $\mathcal X_{ab}$ gains or loses the single voxel $i$, which is simple for it; by the invariance of the descriptors under simple deformations~\cite{bertrand1994simple} and \cref{prop:betti}, all topological constraints remain satisfied. If $M_a=\{i\}$ or $M_b=\varnothing$, then $T_{26}(i,\cdot)=0$ and (a) fails, so the case of a vanishing or newly created mask is excluded. By \cref{lem:forbidden} hard inclusion and separation mean the absence of contacts of pairs in $\Z$; contacts not involving $i$ are unchanged, and those involving $i$ are allowed by (b). Under a total order the order relations are pairwise along $e_A$, and only pairs containing $i$ change, which (c) checks. Adjacency is (d).
\end{proof}

Conditions (a)--(c) depend only on the labels in the $3\times3\times3$ neighbourhood of $i$ and on the graph; condition (d) is checked in $O(1)$ time from maintained counters $\gamma^6_{kl}$ and $|M_k|$. This is what makes a local optimiser that never leaves $\LA$ possible.

\begin{corollary}[Simultaneous changes]\label{cor:parallel}
Let $u\in\LA$, all masks in hard adjacencies be non-empty, and let $\mathcal J$ be a set of pairwise non-26-adjacent voxels with proposed changes $u_i\to b_i$ satisfying (a)--(c) of \cref{thm:local}. Let $\Delta\gamma^{(i)}_{kl}$ be the change of $\gamma^6_{kl}$ caused by the change at $i$. For each hard adjacency $\{k,l\}$, if $\gamma^6_{kl}(u)+\sum_{i\in\mathcal J}\min\{\Delta\gamma^{(i)}_{kl},0\}<1$, reject all changes with $\Delta\gamma^{(i)}_{kl}<0$. Then the accepted changes commute, the accepted set does not depend on the order of summation, and the result belongs to $\LA$.
\end{corollary}

The integer reduction in the corollary is what makes the parallel scheme of \cref{sec:par} deterministic.

\subsection{Operator--graph functional}
\label{sec:functional}

With $D_i^k=-\ln(P_i^k+\varepsilon)$, a symmetric compatibility matrix $A$ ($A_{aa}=0$, $A_{ab}=A_{ba}\ge0$) and the soft violation measures $\tilde\chi_r$ (weighted contact counts $\sum\bar\omega_{ij}^{kl}$ for soft separation and inclusion, a directed weighted count of inversions for soft order, and $\chi_r$ for soft adjacency), the \emph{operator--graph functional} is
\begin{equation}\label{eq:EOG}
\EOG(u)=\sum_{i\in\Om}D_i^{u_i}+\lambda_{\mathrm{gr}}\!\!\sum_{\{i,j\}\in\E_\rho}\!\!A_{u_iu_j}\bar\omega_{ij}^{u_iu_j}+\sum_{r\in\Rs}\lambda_r\tilde\chi_r(u)+\lambda_{\mathrm{con}}\sum_{k\ne0}w_k\max\bigl(0,\Ncc(M_k)-1\bigr),
\end{equation}
and the segmentation problem is
\begin{equation}\label{eq:problem}
u^*\in\argmin_{u\in\LA}\EOG(u).
\end{equation}
All terms except the first are non-negative, so $\EOG(u)\ge E_*:=\sum_i\min_kD_i^k$. If $\LA\ne\varnothing$, the minimum is attained. Sufficient conditions for $\LA\ne\varnothing$ hold for tree-shaped inclusion graphs and for layered graphs on boxes of modest size~\cite{pylov_cn_graph}, and $\LA\ne\varnothing$ whenever the reference labeling satisfies the hard constraints. The optimal value is Lipschitz in $P$ and in $I$ with explicit constants. The threshold, Potts--Gaussian, Boykov--Jolly and single-kernel CRF models are special cases of~\eqref{eq:EOG} with suitable parameters and empty $\Rr$, and the random walker is a special case of its quadratic continuous form~\cite{pylov_injoit_func}.

\begin{theorem}[Hard relations as infinite penalties]\label{thm:infinite}
Let $\rho$ be at least the length of the main lattice diagonal, so that all 26-neighbour pairs are edges. Let $A^\infty$ coincide with $A$ except that $A_{ab}=+\infty$ for $(a,b)\in\Z$, and let $E^\infty_{\mathrm{OG}}$ be~\eqref{eq:EOG} with $A^\infty$. On the set of labelings that satisfy all constraints of $\LA$ except hard inclusion and separation, $E^\infty_{\mathrm{OG}}=\EOG$ on $\LA$ and $E^\infty_{\mathrm{OG}}=+\infty$ outside it. Consequently, any lower bound on $\min_{u\in\U}\Epair(u)$, where $\Epair$ is the sum of the pairwise terms of $E^\infty_{\mathrm{OG}}$ (unary, graph and soft inclusion, separation and order), is a lower bound on the optimal value of~\eqref{eq:problem}.
\end{theorem}

\begin{proof}
By \cref{lem:forbidden}, a labeling satisfies hard inclusion and separation iff no edge carries a pair in $\Z$, and all weights are positive, so the graph term is finite exactly on such labelings. The dropped terms (soft adjacency, connectivity) are non-negative, and the dropped constraints only shrink the feasible set, so $\min_{\U}\Epair\le\min_{\LA}\EOG$.
\end{proof}

\section{Certified relaxation}
\label{sec:method}

\subsection{The relaxation method}
\label{sec:algo}

\begin{assumption}\label{ass:init}
The initial labeling $u^{(0)}$ belongs to $\LA$.
\end{assumption}

For a single volume, $u^{(0)}$ is built from the maximum-membership labeling by a deterministic restoration (classes are processed from outer to nested; surplus components are relabelled to the enclosing class, required cavities are filled, forbidden contacts are resolved), followed by an exact membership test. For tree-shaped and layered graphs a witness labeling from the non-emptiness proof is used if restoration fails; otherwise the method reports an initialisation failure. On coarse-to-fine schemes and in time series, $u^{(0)}$ comes from the previous level or frame and is admissible by construction.

Voxels with confident membership, $P_i^{u_i}\ge\tau_P$ and $U_i\le\tau_U$, form a fixed set; the remaining voxels form the refinement domain $\Orel$. For $i\in\Orel$ the candidate labels are those of its 26-neighbours together with the background, $\mathcal K_i(u)=(\{u_j:\nu(j)-\nu(i)\in\Scc_{26}\}\cup\{0\})\setminus\{u_i\}$, and the admissible moves are
\[
\mathcal M(u)=\{(i,b):\ i\in\Orel,\ b\in\mathcal K_i(u),\ u^{i\to b}\in\LA\},
\]
decided exactly: first by \cref{thm:local} and, if a local condition fails, by a direct membership test of the changed labeling restricted to the affected sets. The increment $\Delta E_i(a\to b)=\EOG(u^{i\to b})-\EOG(u)$ is computed exactly from the neighbours of $i$ (the connectivity term from topological numbers or by a recount of components). The acceptance threshold is
\begin{equation}\label{eq:threshold}
\vartheta_i=\vartheta_0+\vartheta_U(1-U_i)+\vartheta_q q_i,\qquad \vartheta_0>0,\ \vartheta_U,\vartheta_q\ge0,
\end{equation}
where the confidence margin $q_i\in[0,1]$ is the difference between the two largest components of $P_i$. The threshold is higher where the membership field is confident, which suppresses label oscillations on boundaries.

\begin{algorithm}[t]
\caption{Multi-class operator--graph relaxation (OGR)}\label{alg:ogr}
\begin{algorithmic}[1]
\Require operator representation, graph $G_A$, $u^{(0)}\in\LA$, parameters
\State compute forbidden pairs $\Z$, thresholds $\vartheta_i$, $\Orel$, counters $\gamma^6,\gamma^{26},|M_k|,\Ncc(M_k)$, $\EOG(u^{(0)})$; $t\gets0$
\Repeat
  \State compute priorities $\pi_i=U_i(1-q_i)\bigl(1+\tfrac{1}{|\mathcal N(i)|}\sum_{j}\one\{u_j\ne u_i\}\bigr)$
  \State active set $R^{(t)}=\{i\in\Orel:\pi_i\ge\tau_R$ or $i$ has a 26-neighbour with another label$\}$; $R^{(t)}=\Orel$ on a control pass
  \For{$i\in R^{(t)}$ in decreasing priority (ties: lexicographic)}
    \State $b^*_i\gets$ smallest label in $\argmin\{\Delta E_i(u_i\to b):(i,b)\in\mathcal M(u)\}$
    \If{$\Delta E_i(u_i\to b^*_i)\le-\vartheta_i$} \State $u_i\gets b^*_i$; update counters \EndIf
  \EndFor
  \State apply the stopping rule; $t\gets t+1$
\Until{stop}
\State \Return $u_{\mathrm{out}}$, $\EOG(u_{\mathrm{out}})$, number of passes, stopping reason
\end{algorithmic}
\end{algorithm}

\paragraph{Stopping rule.} After an ordinary pass with no change, or with relative energy decrease below $\delta_E$ and share of changed voxels below $\delta_L$, a \emph{control pass} over all of $\Orel$ is performed; a control pass without changes stops the method with the flag ``stationary''. The number of passes is capped by $N_{\max}$.

\begin{theorem}[Invariance, descent, termination]\label{thm:ogr}
Under \cref{ass:init}, for \cref{alg:ogr}:
(a) every intermediate labeling belongs to $\LA$;
(b) every accepted change at voxel $i$ decreases $\EOG$ by at least $\vartheta_i\ge\vartheta_0$;
(c) the number of accepted changes $n_{\mathrm{ch}}$ and the number of passes $T$ satisfy
\begin{equation}\label{eq:bound}
n_{\mathrm{ch}}\le\frac{\EOG(u^{(0)})-E_*}{\vartheta_0},\qquad T\le\min\{N_{\max},\,2n_{\mathrm{ch}}+2\};
\end{equation}
(d) the output is a deterministic function of the volume, the parameters and $u^{(0)}$ for a fixed order of floating-point operations.
\end{theorem}

\begin{proof}
(a) Induction on accepted changes: a change is accepted only if $(i,b)\in\mathcal M(u)$, and this decision is exact. (b) The increment is exact, so $\EOG$ decreases by $-\Delta E_i\ge\vartheta_i$; $\vartheta_i\ge\vartheta_0$ since all terms of~\eqref{eq:threshold} are non-negative. (c) $\EOG(u)\ge E_*>-\infty$ for every $u$; by (b), $E_*\le\EOG(u^{(0)})-n_{\mathrm{ch}}\vartheta_0$. A pass without changes is followed by a control pass, and a control pass without changes is the last one; hence the number of passes without changes is at most the number of passes with changes plus one, and passes with changes are at most $n_{\mathrm{ch}}$. (d) All quantities are given by explicit formulas, traversal order and tie-breaking are fixed, and the method has no random elements.
\end{proof}

\begin{remark}[Floating point]
The increment is a sum of at most $n_\Delta=2+2|\Scc_{26}|(1+|\Rs|)$ terms, so its rounding error is at most $\gamma_{n_\Delta}B_i$, with $\gamma_n=n\mathbf u/(1-n\mathbf u)$ and $B_i$ the sum of absolute values of the terms~\cite{higham2002accuracy}. If $\vartheta_0>\gamma_{n_\Delta}\max_iB_i$, (b) and (c) hold for exact values with $\vartheta_0$ replaced by $\vartheta_0-\gamma_{n_\Delta}\max_iB_i$; in double precision this is satisfied with a margin of many orders of magnitude.
\end{remark}

\begin{remark}
The method of~\cite{pylov2026ispras} accepted a change by comparing per-voxel normalised costs. For $K\ge3$ such a rule can increase the functional, and \cref{sec:exp-rule} shows that it does so on real data. This is why \cref{alg:ogr} uses the exact increment.
\end{remark}

A labeling $u\in\LA$ is \emph{$\vartheta$-stationary} if $\Delta E_i(u_i\to b)>-\vartheta_i$ for all $(i,b)\in\mathcal M(u)$; its \emph{stationarity margin} at $i\in\Orel$ is $m_i(u)=\min\{\Delta E_i(u_i\to b)+\vartheta_i:(i,b)\in\mathcal M(u)\}$ (with $\min\varnothing=+\infty$).

\begin{theorem}[Stationarity]\label{thm:stationary}
If \cref{alg:ogr} stops with the flag ``stationary'', $u_{\mathrm{out}}$ is $\vartheta$-stationary. Conversely, if $u^{(0)}$ is $\vartheta$-stationary, the method stops after two passes with $u_{\mathrm{out}}=u^{(0)}$.
\end{theorem}

\begin{proof}
The last pass is a control pass over all of $\Orel$ with no accepted change, so the labeling did not change during it and every voxel had no admissible candidate with $\Delta E_i\le-\vartheta_i$, i.e.\ $m_i(u_{\mathrm{out}})>0$. The converse is immediate from the stopping rule.
\end{proof}

\paragraph{Stability.} Let $P'$ be another membership field for the same volume and $\Delta E'$ the corresponding increments. Using the Lipschitz property of the weights, $|\Delta E_i(a\to b)-\Delta E'_i(a\to b)|\le\beta_i$ with
\[
\beta_i=2\max_k|D_i^k-D_i'^k|+2(\lambda_{\mathrm{gr}}A_{\max}+\Lambda)\sum_{j\in\mathcal N(i)}\max_k|\omega_{ij}^k-\omega_{ij}'^k|\ \le\ L_i\max_{j\in\{i\}\cup\mathcal N(i)}\|P_j-P'_j\|_\infty,
\]
where $\Lambda$ is the sum of weights of soft pairwise relations and $L_i$ is explicit.

\begin{theorem}[Stationarity certificate]\label{thm:certificate}
Let $u$ be $\vartheta$-stationary for $P$ with margins $m_i$, and let $\vartheta'_i$ be the thresholds for $P'$. Then $u$ satisfies the stationarity condition for $P'$ at every voxel with $m_i>\beta_i+|\vartheta_i-\vartheta'_i|$. In particular, if this holds for all $i\in\Orel$, \cref{alg:ogr} started from $u$ with field $P'$ and the same refinement domain returns $u$ after two passes.
\end{theorem}

The theorem localises the effect of a perturbation to the set $\mathcal V(P,P')=\{i:m_i\le\beta_i+|\vartheta_i-\vartheta'_i|\}$, which is computed without solving the perturbed problem. A trajectory version holds as well: if every decision along the trajectory for $P$ has a margin exceeding the corresponding perturbation bound and the traversal order does not depend on the field, the trajectories and results for $P$ and $P'$ coincide, and the perturbation radius for which this is guaranteed is computed from one run~\cite{pylov_nsu_conv}.

\subsection{Lower bound from a dual relaxation}
\label{sec:dual}

Write $\Epair(u)=\sum_iD_i^{u_i}+\sum_{\{i,j\}\in\E_\rho}E_{ij}(u_i,u_j)$ with
\[
E_{ij}(a,b)=\lambda_{\mathrm{gr}}A^\infty_{ab}\bar\omega_{ij}^{ab}+\sum_{r\in\Rs\setminus\Radj}\lambda_r\bar\omega_{ij}^{ab}\one_r^{ij}(a,b)+\infty\cdot\one^{ij}_{\mathrm{ord}}(a,b),
\]
where $\one^{ij}_r$ marks pairs penalised by soft relation $r$ on edge $\{i,j\}$, and $\one^{ij}_{\mathrm{ord}}$ marks pairs forbidden by a hard total order on consecutive voxels along $e_A$. For dual variables $p_{ij}(a)$ (one vector per directed edge) define the reparametrised costs
\[
\hat D_i^k(p)=D_i^k+\sum_{j\in\mathcal N(i)}p_{ij}(k),\qquad \hat E_{ij}(a,b;p)=E_{ij}(a,b)-p_{ij}(a)-p_{ji}(b),
\]
and the bound
\begin{equation}\label{eq:Elb}
\Elb(p)=\sum_{i\in\Om}\min_k\hat D_i^k(p)+\sum_{\{i,j\}\in\E_\rho}\ \min_{a,b:\,E_{ij}(a,b)<\infty}\hat E_{ij}(a,b;p).
\end{equation}

\begin{theorem}[Valid lower bound]\label{thm:lb}
Under the conditions of \cref{thm:infinite} and $\LA\ne\varnothing$: (a) $\Epair(u)=\sum_i\hat D_i^{u_i}(p)+\sum_{\{i,j\}}\hat E_{ij}(u_i,u_j;p)$ for all $u$ and $p$; (b) for every $p$, $\Elb(p)\le E_{\mathrm{LP}}\le\min_{u\in\LA}\EOG(u)$, where $E_{\mathrm{LP}}$ is the optimum of the local-polytope relaxation of $\Epair$ with $y_{ij}(a,b)=0$ on infinite entries; (c) $\Elb(0)=E_*$.
\end{theorem}

\begin{proof}
(a) Each $p_{ij}(u_i)$ appears once with each sign. (b) For a feasible point $(y,(y_{ij}))$ of the local polytope, the marginalisation constraints give $\sum_{a,b}p_{ij}(a)y_{ij}(a,b)=\sum_ap_{ij}(a)y_i^a$, so the LP objective equals $\sum_i\sum_k\hat D_i^ky_i^k+\sum_{\{i,j\}}\sum_{a,b}\hat E_{ij}(a,b)y_{ij}(a,b)$, which is at least $\Elb(p)$ because $y_i$ and $y_{ij}$ are probability vectors supported on finite entries. Integral points of the polytope are labelings, so $E_{\mathrm{LP}}\le\min_{\U}\Epair\le\min_{\LA}\EOG$ by \cref{thm:infinite}. (c) At $p=0$, $\min_{a,b}E_{ij}(a,b)=E_{ij}(a,a)=0$.
\end{proof}

The bound is maximised by block-coordinate ascent over edges: with $r_i^a=\hat D_i^a-p_{ij}(a)$,
\[
p_{ij}(a)\gets\tfrac12\Bigl(\min_b\bigl[E_{ij}(a,b)+r_j^b\bigr]-r_i^a\Bigr),\qquad p_{ji}(b)\gets\tfrac12\Bigl(\min_a\bigl[E_{ij}(a,b)+r_i^a\bigr]-r_j^b\Bigr),
\]
which maximises $\Elb$ over the two edge vectors; starting from $p=0$, the sequence of bounds is non-decreasing and contained in $[E_*,\min_{\LA}\EOG]$. One update costs $O(K^2)$ and a sweep $O(K^2|\E_\rho|)$ with $2K|\E_\rho|$ stored numbers. The bound is valid after any number of sweeps.

For $u\in\LA$ define the gap $g(u,p)=\EOG(u)-\Elb(p)$ and the relative gap $\grel(u,p)=g(u,p)/(\EOG(u)-E_*)$. Let $\hat u^{\mathrm d}_i$ be the smallest minimiser of $\hat D_i^k(p)$ and $\hat m_i(p)\ge0$ the difference between the second smallest and the smallest $\hat D_i^k(p)$.

\begin{theorem}[Certified suboptimality]\label{thm:gap}
For $u\in\LA$ and any $p$:
(a) $0\le\EOG(u)-\min_{\LA}\EOG\le g(u,p)$, and if $\Elb(p)\ge E_*$ then $(\EOG(u)-\min_{\LA}\EOG)/(\EOG(u)-E_*)\le\grel(u,p)\le1$;
(b) $g(u,p)=\sum_iG_i+\sum_{\{i,j\}}G_{ij}+E_{\mathrm{np}}(u)$ with non-negative voxel terms $G_i=\hat D_i^{u_i}-\min_k\hat D_i^k$, edge terms $G_{ij}=\hat E_{ij}(u_i,u_j)-\min_{a,b}\hat E_{ij}(a,b)$ and the non-pairwise part $E_{\mathrm{np}}(u)\ge0$ (soft adjacency, connectivity);
(c) every $v\in\LA$ with $\EOG(v)\le\EOG(u)+\tau$ satisfies $\sum_{i:v_i\ne\hat u_i^{\mathrm d}}\hat m_i(p)\le g(u,p)+\tau$.
\end{theorem}

\begin{proof}
(a) follows from \cref{thm:lb}(b). (b) Subtract~\eqref{eq:Elb} from the representation in \cref{thm:lb}(a) plus $E_{\mathrm{np}}$. (c) For $v$, (a) of \cref{thm:lb} and non-negativity of $G_{ij}$ and $E_{\mathrm{np}}$ give $\EOG(v)\ge\Elb(p)+\sum_iG_i(v)\ge\Elb(p)+\sum_{v_i\ne\hat u_i^{\mathrm d}}\hat m_i$, and $\EOG(v)\le\Elb(p)+g(u,p)+\tau$.
\end{proof}

Part (b) localises the gap to voxels and edges, part (c) bounds the number of voxels in which any optimal labeling can differ from $\hat u^{\mathrm d}$, and hence the volume error of each class with respect to an optimal solution. If $\hat u^{\mathrm d}$ minimises every reparametrised edge term, then $\Epair(\hat u^{\mathrm d})=\Elb(p)=\min_\U\Epair$; if moreover $\hat u^{\mathrm d}\in\LA$ and $E_{\mathrm{np}}(\hat u^{\mathrm d})=0$, it is a certified global solution of~\eqref{eq:problem}. Since in general $\hat u^{\mathrm d}\notin\LA$, we use it only to restart the primal method (\cref{alg:dual}).

\begin{algorithm}[t]
\caption{Dual-guided refinement}\label{alg:dual}
\begin{algorithmic}[1]
\State run \cref{alg:ogr}, obtain $u_{\mathrm{out}}$; compute $p$ by ascent from $p=0$, $\Elb(p)$ and $g(u_{\mathrm{out}},p)$
\If{$\grel(u_{\mathrm{out}},p)\le g_{\mathrm{tol}}$} \State \Return $u_{\mathrm{out}}$ with the bounds of \cref{thm:gap} \EndIf
\State build $\hat u^{\mathrm d}$; if $\hat u^{\mathrm d}\notin\LA$, restore admissibility with $\hat D(p)$ in place of $-\ln P$
\State run \cref{alg:ogr} from the result, obtain $u^{\mathrm d}_{\mathrm{out}}$
\State \Return the one of $u_{\mathrm{out}},u^{\mathrm d}_{\mathrm{out}}$ with smaller $\EOG$, with the bounds of \cref{thm:gap} for the same $p$
\end{algorithmic}
\end{algorithm}

\subsection{Exact multilevel scheme}
\label{sec:ml}

Level $n+1$ is obtained from level $n$ by merging voxels into blocks with factors $\iota_m\in\{1,2\}$ per axis: an axis is coarsened if $2\delta_m^{\langle n\rangle}\le\sqrt2\max_{m'}\delta_{m'}^{\langle n\rangle}$ and the box has at least two voxels along it (semi-coarsening that equalises anisotropic spacing), and the axis $e_A$ is never coarsened if layer constraints are present. Let $B(i)$ be the block of coarse voxel $i$ and $(\pr u)_{i'}=u_{\mathrm{bl}(i')}$ the prolongation. Costs and weights are aggregated:
\begin{equation}\label{eq:coarse}
D_i^{k,\langle n+1\rangle}=\sum_{i'\in B(i)}D_{i'}^{k,\langle n\rangle},\qquad
\omega_{ij}^{k,\langle n+1\rangle}=\sum_{\{i',j'\}\in\E^{\langle n\rangle}:\ i'\in B(i),\,j'\in B(j)}\omega_{i'j'}^{k,\langle n\rangle},
\end{equation}
and analogously for the directed pairs used by order relations. The functional $E^{\langle n+1\rangle}$ and the class $\LA^{\langle n+1\rangle}$ are defined by the same formulas on the coarse lattice.

\begin{theorem}[Exact coarsening]\label{thm:coarse}
For every labeling $u$ of level $n+1$: (a) $u\in\LA^{\langle n+1\rangle}$ iff $\pr u\in\LA^{\langle n\rangle}$; (b) $E^{\langle n+1\rangle}(u)=E^{\langle n\rangle}(\pr u)$.
\end{theorem}

\begin{proof}[Proof sketch]
(a) Two coarse voxels are 26- (6-)adjacent iff some of their fine voxels are, so contacts of class pairs are present at one level iff at the other, which covers inclusion, separation and adjacency; the order condition transfers because $e_A$ is either not coarsened or blocks are aligned with it. Prolongation replaces every coarse voxel by a box of fine voxels, which preserves the cubical complex up to homotopy equivalence; hence the descriptors $\Ncc,\Ncav,\Ntun$ of all masks and accumulated regions coincide. (b) Unary terms agree by~\eqref{eq:coarse}; edges inside a block contribute $A_{aa}=0$; edges between blocks with labels $a,b$ contribute $\lambda_{\mathrm{gr}}A_{ab}\sum(\omega^a_{i'j'}+\omega^b_{i'j'})/2=\lambda_{\mathrm{gr}}A_{ab}\bar\omega^{ab,\langle n+1\rangle}_{ij}$ because the mean weight is linear; soft relation measures group in the same way, and the connectivity term agrees by (a).
\end{proof}

Hence the coarse optimum is an upper bound on the fine one, and the prolongation of any admissible coarse result satisfies \cref{ass:init} on the finer level. The multilevel method solves the coarsest level with \cref{alg:ogr}, prolongs the result, and on each finer level runs \cref{alg:ogr} in a band of radius $r_{\mathrm b}$ around class boundaries, doubling the band (at most $n_{\mathrm{ext}}$ times) whenever changes reach its edge; a final run on the finest level uses the full $\Orel$.

\begin{theorem}[Multilevel guarantees]\label{thm:ml}
If the coarsest initial labeling is admissible, then all labelings produced at every level are admissible, $\EOG(u_{\mathrm{out}})\le E^{\langle0\rangle}(u^{\langle0\rangle}_{\mathrm{out}})\le E^{\langle1\rangle}(u^{\langle1\rangle}_{\mathrm{out}})\le\dots$, the number of runs of \cref{alg:ogr} is at most $(N_{\mathrm{lev}}-1)(n_{\mathrm{ext}}+1)+2$, the output is $\vartheta$-stationary if the last run stops with this flag, and the result is deterministic.
\end{theorem}

The proof combines \cref{thm:ogr,thm:stationary} with \cref{thm:coarse}; \cref{thm:ogr} uses only $A\ge0$ and positive weights and therefore holds on coarse levels, where costs are no longer of the form $-\ln(P+\varepsilon)$. Recomputing weights from a downsampled image instead of aggregating them would change the balance between the volume and surface terms by a level-dependent factor; aggregation avoids this.

\subsection{Deterministic parallel scheme}
\label{sec:par}

The colouring $c(i)=(\nu_1(i)\bmod2)+2(\nu_2(i)\bmod2)+4(\nu_3(i)\bmod2)$ partitions the lattice into eight classes of pairwise non-26-adjacent voxels. Split $\EOG=\Eloc+\Enl$, where $\Enl$ collects soft adjacency and connectivity, and let $\Lambda_{\mathrm{nl}}$ bound $-\Delta\Enl$ from above for any single change. For colours $c=0,\dots,7$ in turn, the parallel pass performs (i) a parallel phase computing, for all active voxels of colour $c$, the local increments $\Delta E^{\mathrm{loc}}_i$ and conditions (a)--(c) of \cref{thm:local}, and selecting candidates with $\min_b\Delta E^{\mathrm{loc}}_i(u_i\to b)\le-\vartheta_i+\Lambda_{\mathrm{nl}}$; and (ii) a sequential phase processing the candidates in lexicographic order with non-local increments, condition (d) and, where needed, direct membership tests.

\begin{theorem}[Bitwise reproducibility]\label{thm:par}
Under \cref{ass:init}: (a) each pass of the parallel scheme produces the same sequence of labelings as a pass of \cref{alg:ogr} with the same active set traversed by increasing colour and lexicographically within a colour; (b) \cref{thm:ogr,thm:stationary} hold for the parallel scheme, and the traversal-order condition of the trajectory stability result holds for any two fields; (c) the result does not depend on the number of threads, on the distribution of voxels among them or on their execution order, and is reproduced bitwise on machines with identical floating-point arithmetic.
\end{theorem}

\begin{proof}[Proof sketch]
Within a colour, voxels are not 26-adjacent, so a change at one of them does not affect the local increment or conditions (a)--(c) at another; the values computed in phase (i) are those the sequential method would compute. A voxel that is not a candidate has $\Delta E_i\ge\Delta E^{\mathrm{loc}}_i-\Lambda_{\mathrm{nl}}>-\vartheta_i$ and would not be changed sequentially; candidates are processed in phase (ii) in the sequential order and state. (b) and (c) follow, since phase (i) has no cross-thread data dependencies.
\end{proof}

\paragraph{Complexity.} Building the representation costs $O(K|\Scc_{26}|N)$; an ordinary pass without direct membership tests costs $O(|R^{(t)}|(K|\Scc_{26}|+K\log K)+|R^{(t)}|\log|R^{(t)}|+N)$; memory is $O(K|\Scc_{26}|N)$ numbers if weights are stored and $O(KN)$ if they are recomputed on access. The total size of all levels of the multilevel scheme is at most $4N$ and was below $1.75N$ in our experiments.

\section{Hybrid neural--operator--graph model}
\label{sec:hybrid}

In the hybrid model a network produces logits, $P$ is their softmax and $D=-\ln(P+\varepsilon)$. A continuous relaxation layer then refines the class probabilities, and at inference time its output serves as the membership field of \cref{alg:ogr}. Let $\mathcal Y=\Delta_K^{\Om}$ and define the operator
\[
\mathfrak M_{(i,k),(j,l)}=A_{kl}\bar\omega_{ij}^{kl}/c_\omega\ \text{ for }j\in\mathcal N(i),\qquad \mathfrak M_{(i,k),(j,l)}=0\ \text{ otherwise},
\]
with $c_\omega=\max_i\sum_{j\in\mathcal N(i)}\omega^{(b)}_{ij}$; for pairs in $\Z$ a finite value of $A$ is used. The matrix $\mathfrak M$ is symmetric and non-negative because $A$ is symmetric and $\bar\omega^{kl}_{ij}=\bar\omega^{lk}_{ji}$.

\begin{definition}
The \emph{continuous relaxation with temperature $T>0$} is the map $F_T:\mathcal Y\to\mathcal Y$,
\begin{equation}\label{eq:layer}
F_T(y)_i=s\Bigl(-\frac{D_i+\lambda_{\mathrm{gr}}(\mathfrak My)_i}{T}\Bigr),\qquad s(z)_k=\frac{e^{z_k}}{\sum_le^{z_l}}.
\end{equation}
\end{definition}

\begin{theorem}[Variational meaning, contraction, differentiability]\label{thm:layer}
(a) The fixed points of $F_T$ are exactly the interior stationary points of
$\tilde E_T(y)=\sum_{i,k}D_i^ky_i^k+\frac{\lambda_{\mathrm{gr}}}{2}y^\top\mathfrak My+T\sum_{i,k}y_i^k\ln y_i^k$, and at indicator vectors of a labeling $u$ the first two terms equal $\sum_iD_i^{u_i}+(\lambda_{\mathrm{gr}}/c_\omega)\sum_{\{i,j\}}A_{u_iu_j}\bar\omega^{u_iu_j}_{ij}$.
(b) $F_T$ is Lipschitz in the Euclidean norm with constant $L_F=\lambda_{\mathrm{gr}}\|\mathfrak M\|_2/(2T)\le\lambda_{\mathrm{gr}}\|A\|_\infty/(2T)$; if $L_F<1$, the fixed point $y^*$ is unique and the iterations converge linearly with the a~posteriori bound $\|y^{(t+1)}-y^*\|_2\le\frac{L_F}{1-L_F}\|y^{(t+1)}-y^{(t)}\|_2$.
(c) If $L_F<1$ near the layer parameters $\theta$, then $y^*(\theta)$ is infinitely differentiable, $\partial y^*/\partial\theta=(I-J_F)^{-1}\partial F_T/\partial\theta$, and the gradient of a training loss is obtained from the adjoint fixed point $\xi=J_F^\top\xi+\nabla_yE(y^*)$, whose iterations converge with error at most $L_F^{m+1}\|\nabla_yE(y^*)\|_2/(1-L_F)$ after $m$ steps.
\end{theorem}

\begin{proof}[Proof sketch]
(a) The entropy term forces interior minimisers; the Lagrange conditions on each simplex are exactly $y_i=F_T(y)_i$ since $\mathfrak M$ is symmetric. (b) The Jacobian of the softmax is $\operatorname{diag}(s)-ss^\top$, symmetric with spectral norm at most $1/2$, and, $\mathfrak M$ being symmetric,
\[
\|\mathfrak M\|_2\le\|\mathfrak M\|_\infty\le\max_k\sum_lA_{kl}\cdot\max_i\sum_j\omega^{(b)}_{ij}/c_\omega=\|A\|_\infty,
\]
since $\bar\omega^{kl}_{ij}\le\omega^{(b)}_{ij}$. (c) Implicit function theorem; $\|J_F\|_2\le L_F<1$.
\end{proof}

To keep the contraction during training, after every optimiser step we set
\[
\lambda_{\mathrm{gr}}\gets\min\bigl\{\lambda_{\mathrm{gr}},\ 2TL_F^{\max}/\|A\|_\infty\bigr\},\qquad 0<L_F^{\max}<1,
\]
which guarantees $L_F\le L_F^{\max}$ for any input; a penalty on the estimated $L_F$ alone does not. The layer does not enforce hard constraints: its output is a probabilistic labeling whose argmax need not be in $\LA$. Hard constraints and all non-pairwise terms enter only through the discrete stage, which is \cref{alg:ogr} with $P=y^*$ and inherits \cref{thm:ogr,thm:stationary}. For an ensemble, \cref{thm:certificate} applied to each member's fixed point certifies for which members the discrete result would remain stationary.

\begin{figure}[t]
\centering
\resizebox{\linewidth}{!}{%
\begin{tikzpicture}[node distance=6mm and 7mm, every node/.style={font=\small},
  box/.style={draw,rounded corners=2pt,align=center,minimum height=9mm,inner sep=3pt},
  >=Stealth]
\node[box] (img) {Volume $I$};
\node[box,right=of img] (net) {Network\\ ensemble};
\node[box,right=of net] (lay) {Relaxation layer\\ $y^*=F_T(y^*)$};
\node[box,right=of lay] (init) {Initialisation\\ $u^{(0)}\in\LA$};
\node[box,right=of init] (ogr) {Algorithm~\ref{alg:ogr}\\ (parallel, multilevel)};
\node[box,below=of ogr] (dual) {Dual bound\\ $\Elb$, gap $g$};
\node[box,below=of lay] (graph) {Relation graph $G_A$,\\ topological constraints};
\draw[->] (img) -- node[above]{} (net);
\draw[->] (net) -- node[above]{$D$} (lay);
\draw[->] (lay) -- node[above]{$P$} (init);
\draw[->] (init) -- (ogr);
\draw[->] (ogr) -- (dual);
\draw[->] (graph) -- (lay);
\draw[->] (graph) -| (init);
\draw[->] (graph) -- (dual);
\draw[->,dashed] (lay.north) to[bend right=25] node[above]{implicit gradient} (net.north);
\end{tikzpicture}}
\caption{Hybrid model. Training back-propagates through the fixed point of the layer (dashed); at inference the discrete stage enforces $\LA$ and the dual bound certifies the distance to the optimum of~\eqref{eq:problem}.}
\label{fig:pipeline}
\end{figure}
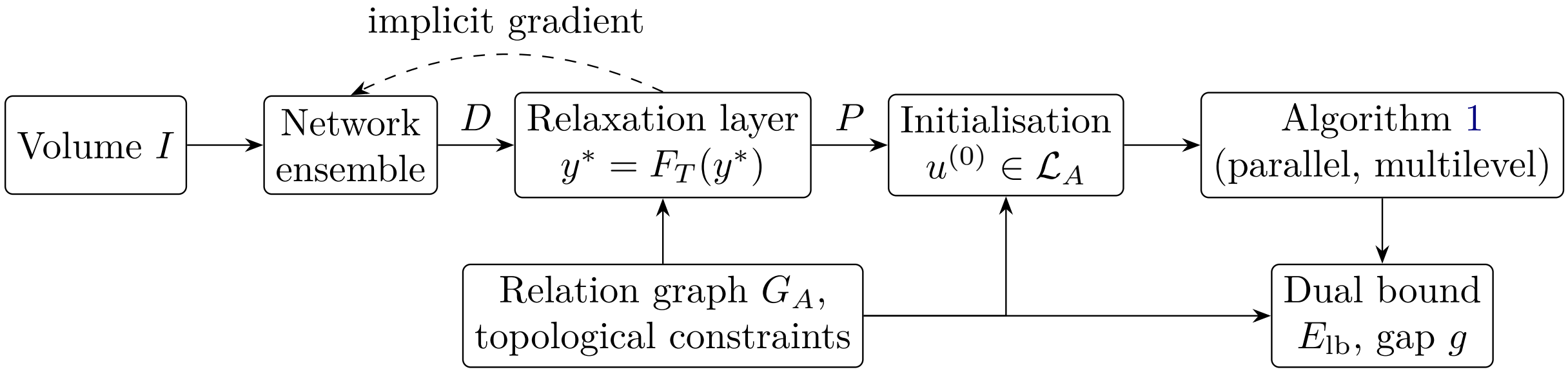

\section{Experiments}
\label{sec:exp}

\subsection{Data and protocol}

All experiments use open data only. \emph{ACDC}~\cite{bernard2018acdc}: cine MRI of 150 patients, end-diastolic and end-systolic frames (300 volumes), classes background, LV cavity, LV myocardium, RV. \emph{M\&Ms-1}~\cite{campello2021mms}: 345 labelled short-axis series from four vendors, used without retuning. \emph{MM-WHS}~\cite{zhuang2019mmwhs}: 20 CT training volumes, eight classes (background, LV, RV, left and right atria, LV myocardium, ascending aorta, pulmonary artery). \emph{KiTS21}~\cite{heller2023kits21}: CT volumes with a separate region of interest per kidney (59 regions from the first 30 cases), classes background, kidney, tumour, cyst. \emph{Phantoms}: synthetic heart and kidney objects, nested shells ($K=3,5,7$) and ordered layers ($K=4,6,8$) on isotropic $1\times1\times1$ and anisotropic $0.7\times1.0\times2.5$~mm lattices with several noise levels.

\paragraph{Graphs.} ACDC: myocardium $\supset$ LV with exit to the background (the base of the ventricle is open), separation LV--RV, adjacency myocardium--LV and myocardium--RV are hard; the accumulated region of the myocardium is connected and has no cavities; connectivity of LV, myocardium and RV is soft ($\lambda_{\mathrm{con}}=1$). Because the slice spacing is 5--10~mm, hard contacts are evaluated on in-plane offsets. MM-WHS: myocardium $\supset$ LV with exits to the left atrium and the aorta, hard adjacency of the myocardium with LV and RV, soft connectivity of all structures. KiTS21: kidney $\supset$ tumour, kidney $\supset$ cyst, tumour and cyst separated, all hard, with topology of the kidney preserved.

\paragraph{Membership fields.} In \cref{sec:exp-conv,sec:exp-rule,sec:exp-exact,sec:exp-stab,sec:exp-dual} the field $P$ is built from class-conditional intensity histograms of the reference labeling (Gaussian likelihoods with true means for phantoms); the fields of \cref{sec:exp-ml} are described there. These experiments test properties of the method---admissibility, descent, termination, bounds, exactness, reproducibility---and not segmentation accuracy; the Dice coefficients they produce (around 0.4 on ACDC) only reflect the weakness of intensity-only fields on MRI. Accuracy is assessed with the hybrid model in \cref{sec:exp-hybrid}.

\paragraph{Parameters and environment.} $\varepsilon=10^{-3}$, $\lambda_{\mathrm{gr}}=0.5$, $\sigma_{P,k}=0.3$, $\mu_U=1$, $\vartheta_0=0.025$, $\vartheta_U=0.075$, $\vartheta_q=0.05$, $\tau_P=0.9$, $\tau_U=0.1$, $\tau_R=0.1$, $N_{\max}=100$, $\delta_E=10^{-5}$, $\delta_L=5\cdot10^{-4}$; $\sigma_I$ is estimated per volume, $\sigma_d=\sigma_g=+\infty$, 26-neighbourhood. Python~3.11.1, NumPy~2.4.6, SciPy~1.17.1, Numba~0.68.0, on an Apple M1 Pro laptop (8 cores, 16~GB). All random quantities use fixed seeds. Numbers are given as median [minimum; maximum] unless stated otherwise.

\subsection{Admissibility, descent and termination}
\label{sec:exp-conv}

\Cref{tab:conv} checks \cref{thm:ogr,thm:stationary} on 300 ACDC volumes and 48 phantoms. Membership in $\LA$ was verified independently with SciPy after every pass. In all 348 volumes every intermediate labeling was admissible, the energy decreased by at least $\vartheta_0$ times the number of changes on every pass, and the output was stationary, with positive margins in every voxel of $\Orel$. The incremental energy agreed with full recomputation up to $1.2\cdot10^{-10}$. The number of changes was at most $0.8\%$ of the bound~\eqref{eq:bound}. On ACDC an admissible initial labeling was obtained by restoration in all 300 cases, so the witness construction was never needed. Repeated runs gave identical labelings, bitwise identical energies and the same number of passes in 348 of 348 cases.

\begin{table}[t]
\centering\small
\caption{\Cref{alg:ogr} on ACDC and phantoms. ``Changes/bound'' is $n_{\mathrm{ch}}$ divided by the first bound in~\eqref{eq:bound}; the three right-hand columns count volumes in which the property held.}
\label{tab:conv}
\resizebox{\linewidth}{!}{%
\begin{tabular}{@{}lrrllccc@{}}
\toprule
Data & $K$ & $n$ & Passes $T$ & Changes/bound & $\LA$ inv. & Descent & Stationary\\
\midrule
ACDC & 4 & 300 & 12 [6; 41] & 0.0044 [0.0025; 0.0077] & 300/300 & 300/300 & 300/300\\
Shells & 3 & 6 & 4 [4; 5] & 0.0023 [0.0016; 0.0027] & 6/6 & 6/6 & 6/6\\
Heart, kidney, layers & 4 & 18 & 8.5 [3; 15] & 0.0024 [$5\cdot10^{-6}$; 0.0058] & 18/18 & 18/18 & 18/18\\
Shells & 5 & 6 & 7 [6; 8] & 0.0024 [0.0020; 0.0027] & 6/6 & 6/6 & 6/6\\
Layers & 6 & 6 & 3.5 [3; 4] & $5.9\cdot10^{-5}$ & 6/6 & 6/6 & 6/6\\
Shells & 7 & 6 & 8 [7; 9] & 0.0035 [0.0025; 0.0043] & 6/6 & 6/6 & 6/6\\
Layers & 8 & 6 & 3.5 [3; 4] & $7.7\cdot10^{-5}$ & 6/6 & 6/6 & 6/6\\
\bottomrule
\end{tabular}}
\end{table}

\subsection{Exact increments versus normalised costs}
\label{sec:exp-rule}

Running the same method with the acceptance rule of~\cite{pylov2026ispras} based on normalised costs showed that 15.9\% [5.5\%; 26.7\%] of the accepted changes \emph{increased} $\EOG$ on ACDC, in all 300 volumes. In 268 of 300 volumes the final energy was higher than with the exact rule, by a median of 5.6\% of $|\EOG|$. On phantoms the median share of energy-increasing changes ranged from 17\% to 53\% depending on the number of classes. This confirms that the exact increment is necessary for monotone descent when $K\ge3$.

\subsection{Comparison with the exact minimum for two classes}
\label{sec:exp-exact}

For $K=2$ (LV versus the rest, Potts model, no constraints) the exact minimum is computed by a minimum cut~\cite{kolmogorov2004what}. On ACDC (300 volumes) the relative excess $(E-E_{\min})/|E_{\min}|$ was 0.298 for the maximum-membership labeling and 0.0328 [0.0043; 0.154] for \cref{alg:ogr}, and the result of \cref{alg:ogr} differed from the exact minimiser in 3.8\% [0.7\%; 34\%] of voxels. On 60 volumes the dual bound satisfied $\Elb\le E_{\min}$ in all cases and was nearly tight, $(E_{\min}-\Elb)/(E_{\min}-E_*)=2.4\cdot10^{-4}$ [$-6\cdot10^{-13}$; 0.0023]; this agrees with the exactness of the local polytope for submodular binary problems. \Cref{alg:dual} reduced the excess of the primal result from 0.123 to $3.1\cdot10^{-4}$ of the initial gap (medians) and reached the exact minimum in 5 of 60 volumes.

\subsection{Stability certificate}
\label{sec:exp-stab}

Membership fields of 40 ACDC volumes and 16 phantoms were perturbed by noise (levels 0.01, 0.05, 0.1) and by intensity shifts (0.1, 0.3, 0.5). The certificate of \cref{thm:certificate} was correct in every case: all voxels at which the labeling ceased to be stationary under $P'$ lay in the predicted set $\mathcal V(P,P')$, and at least 98.6\% of the voxels changed by a warm restart lay next to it. Warm starts changed 0.4--17\% of voxels (medians across levels), cold starts 1.7--43\%. For the trajectory version, perturbations at half of the computed admissible radius left the trajectory and the result unchanged in 40 of 40 ACDC volumes and 16 of 16 phantoms. At ten times the radius, the results still coincided in 21 of 40 ACDC volumes, which shows that the radius is conservative. No violation of the theorem was observed.

\subsection{Dual bound and refinement for four classes}
\label{sec:exp-dual}

\Cref{tab:dual} summarises \cref{thm:lb,thm:gap} and \cref{alg:dual} on 100 ACDC volumes and 24 phantoms, with at most 2000 ascent sweeps. The bound was non-decreasing, never below $E_*$, and the decomposition of the gap held up to $7.2\cdot10^{-8}$. On ACDC the relative gap of the relaxation result was 0.322; dual-guided refinement lowered the energy in 76 of 100 volumes and the certified relative gap to 0.181. On layered phantoms with low noise the gap after refinement was $-5\cdot10^{-15}$, i.e.\ the result is a certified global optimum. On ACDC the decoded labeling $\hat u^{\mathrm d}$ belonged to $\LA$ in only 11 of 100 cases; in the other 89 it contained forbidden pairs, which is why refinement restarts the primal method rather than rounding. The voxel bound of \cref{thm:gap}(c) is informative on phantoms (fewer than 15\% of voxels) but not on ACDC (median 87\%), where the residual gap is large.

\begin{table}[t]
\centering\small
\caption{Relative duality gap (median [min; max]) before and after \cref{alg:dual}; ``Improved'' counts volumes where refinement lowered $\EOG$.}
\label{tab:dual}
\begin{tabular}{@{}lrlll@{}}
\toprule
Data & $n$ & $\grel$, \cref{alg:ogr} & $\grel$, \cref{alg:dual} & Improved\\
\midrule
ACDC ($K=4$) & 100 & 0.322 [0.070; 0.582] & 0.181 [0.004; 0.499] & 76/100\\
Heart phantom, noise 0.08 / 0.16 & 4 & 0.077--0.266 & 0.036--0.140 & 4/4\\
Kidney phantom, noise 0.08 / 0.16 & 4 & 0.262--0.335 & 0.111--0.280 & 4/4\\
Layers $K=4$, noise 0.08 / 0.16 & 4 & 0.0035--0.085 & optimal\,$^{a}$ / 0.029 & 4/4\\
Layers $K=6$, noise 0.08 / 0.16 & 4 & 0.0045--0.075 & 0.0008--0.013 & 4/4\\
Shells $K=3,5$, noise 0.08 / 0.16 & 8 & 0.038--0.329 & 0.0085--0.324 & 8/8\\
\bottomrule
\end{tabular}\\[2pt]
{\footnotesize $^{a}$ gap $-5\cdot10^{-15}$, i.e.\ zero to rounding: a certified global optimum.}
\end{table}

\subsection{Multilevel and parallel schemes}
\label{sec:exp-ml}

Two membership fields were used~\cite{pylov_vmip_ml}. The field $P^{(1)}$ is the histogram likelihood of the reference classes; in contrast-enhanced cardiac CT it hardly separates the chambers from the vessels, which makes it a limiting case of a weak classifier with many label changes and component recounts. The field $P^{(2)}$ mimics a trained classifier: $P^{(1)}$ is multiplied by the reference labeling smoothed with a Gaussian ($\sigma=2.5$ voxels), shifted by $(2,1,-1)$ voxels and mixed with the uniform distribution with weight 0.15, and then normalised. \Cref{tab:ml} and the reference files of the repository refer to $P^{(2)}$ on 20 MM-WHS CT volumes ($N\approx0.87\cdot10^6$ voxels in the region of interest), 59 KiTS21 kidney regions and phantoms; results for $P^{(1)}$ (20 MM-WHS volumes, 118 kidney regions) are quoted from~\cite{pylov_vmip_ml}. \Cref{thm:coarse} held to rounding: the maximal relative difference between $E^{\langle n+1\rangle}(u)$ and $E^{\langle n\rangle}(\pr u)$ was $2\cdot10^{-13}$, and membership in $\LA$ agreed on adjacent levels in all 498 checks, including the anisotropic KiTS21 lattices, where the first level coarsens only the in-plane axes. With $P^{(1)}$ the error was at most $1.5\cdot10^{-11}$, and all 1326 checks over both fields agreed~\cite{pylov_vmip_ml}. Multilevel results were admissible and the chain of \cref{thm:ml} was monotone in every case. The total size of all levels was at most $1.75N$.

Whether the multilevel scheme pays off depends on the field. With $P^{(2)}$ it was slower than the single-level method (median time ratios 0.69 and 0.45): the single-level method needs a median of only 9--12 passes over the active set, a region comparable with the band, while the band of the multilevel scheme had to be doubled twice (median); its energy was slightly higher, by 1.3\% (MM-WHS) and 2\% (KiTS21) of $\EOG-E_*$. With $P^{(1)}$, where the single-level run is dominated by component recounts (a median of $1.4\cdot10^6$ recounts and 33 passes on MM-WHS), the multilevel scheme was faster, with median ratio 1.12 and up to 2.97 on MM-WHS; on KiTS21 the median ratio was 1.01, and the multilevel result had lower energy in 95 of 118 kidney regions (median relative difference $-0.17$), apparently because the coarse solution avoids local minima in which the single-level method stops~\cite{pylov_vmip_ml}. On the synthetic heart it was 1.73$\times$ faster. Starting the dual ascent from prolonged coarse dual variables gave a valid but looser bound than starting from zero, so we do not recommend it.

The parallel scheme produced bitwise identical labelings and energies for 1, 2, 4 and 8 threads in every case, and coincided with \cref{alg:ogr} run in colour order. The speed-up at 8 threads was 2.4 on KiTS21 but only 1.24 on MM-WHS. On MM-WHS the sequential phase took 83\% of the time, because its non-local connectivity terms make most voxels candidates. Time per voxel of a full pass grew from 9.9 to 16.7~$\mu$s as $N$ increased from $2.5\cdot10^5$ to $3.8\cdot10^6$ for one MM-WHS volume, which is consistent with the near-linear complexity.

\begin{table}[t]
\centering\small
\caption{Multilevel (ML) and parallel schemes. Speed-up of ML is $t_{\mathrm{SL}}/t_{\mathrm{ML}}$ (values below 1 mean slower); $\Delta E$ is $(E_{\mathrm{ML}}-E_{\mathrm{SL}})/(E_{\mathrm{SL}}-E_*)$; parallel speed-up at $p=8$ threads.}
\label{tab:ml}
\resizebox{\linewidth}{!}{%
\begin{tabular}{@{}lrcccccc@{}}
\toprule
Data & $n$ & \cref{thm:coarse} err. & $\LA$ agree & ML speed-up & $\Delta E$ & Bitwise equal & Par.\ speed-up\\
\midrule
MM-WHS CT & 20 & $2.0\cdot10^{-13}$ & 120/120 & 0.69 [0.49; 1.18] & 0.013 & 4/4 & 1.24\\
KiTS21 & 59 & $6.5\cdot10^{-14}$ & 354/354 & 0.45 [0.18; 1.18] & 0.020 & 4/4 & 2.40\\
Kidney phantom & 2 & $1.4\cdot10^{-14}$ & 12/12 & 0.70 & 0.026 & 1/1 & 2.45\\
Heart phantom & 2 & $1.7\cdot10^{-14}$ & 12/12 & 1.73 & 0.031 & 1/1 & 1.03\\
\bottomrule
\end{tabular}}
\end{table}

\subsection{Hybrid model on ACDC and M\&Ms-1}
\label{sec:exp-hybrid}

\paragraph{Setup.} An ensemble of five 2D U-Nets (base width 16, four levels, 30 epochs, rotations, flips, scaling, gamma and noise augmentation) was trained through the layer~\eqref{eq:layer} on ACDC patients 001--100. The layer worked in-plane on the 8-neighbourhood with $\lambda_{\mathrm{gr}}=0.4$, $T=1$ and $A=2$ for the pair (LV, RV), and the contraction projection was applied after every step. Patients 101--150 were split into calibration (20) and control (30) subsets, giving 60 control frames. Each M\&Ms-1 vendor was split in halves by patient, and all 344 frames of the control halves were evaluated without retraining. Inputs were resampled to 1.5~mm in-plane, cropped to $160\times160$ and normalised by percentiles. The region of interest is the bounding box of the largest foreground component of the layer output with a 15~mm margin, so no reference is used at inference. We compare four variants: the network (argmax of the ensemble mean); the network with largest-connected-component post-processing per class (a common baseline); the hybrid (layer + \cref{alg:ogr}); and the hybrid with hard connectivity ($\mathcal I^{\mathrm{cc}}_k=\{1\}$). Violations are frames that break any hard relation of the ACDC graph, and extra components are frames in which some class has more than one 26-component.

\begin{table}[t]
\centering\small
\caption{Control frames of ACDC (60) and M\&Ms-1 (344, four vendors). Dice: mean $\pm$ s.d.\ over frames and per class (LV / MYO / RV); HD95: median over frames, mm; last two columns: share of frames.}
\label{tab:hybrid}
\setlength{\tabcolsep}{4pt}
\resizebox{\linewidth}{!}{%
\begin{tabular}{@{}llccccc@{}}
\toprule
Data & Variant & Dice & Dice LV / MYO / RV & HD95 LV / MYO / RV & Violations & Extra comp.\\
\midrule
\multirow{4}{*}{ACDC}
 & Network & $0.910\pm0.030$ & 0.945 / 0.884 / 0.900 & 1.5 / 2.1 / 3.0 & 0.050 & 0.433\\
 & Network + LCC & $0.909\pm0.032$ & 0.941 / 0.886 / 0.900 & 1.5 / 2.1 / 3.0 & 0.033 & 0.000\\
 & Hybrid & $0.909\pm0.032$ & 0.941 / 0.886 / 0.900 & 1.5 / 2.1 / 3.0 & \textbf{0.000} & 0.033\\
 & Hybrid, hard conn. & $0.909\pm0.032$ & 0.941 / 0.886 / 0.900 & 1.5 / 2.1 / 3.0 & \textbf{0.000} & 0.000\\
\midrule
\multirow{4}{*}{M\&Ms-1}
 & Network & $0.861\pm0.060$ & 0.899 / 0.828 / 0.857 & 3.4 / 3.0 / 4.7 & 0.070 & 0.552\\
 & Network + LCC & $0.864\pm0.061$ & 0.902 / 0.831 / 0.860 & 3.0 / 3.0 / 4.7 & 0.032 & 0.000\\
 & Hybrid & $0.862\pm0.076$ & 0.900 / 0.828 / 0.859 & 3.0 / 3.0 / 4.7 & \textbf{0.003} & 0.105\\
 & Hybrid, hard conn. & $0.864\pm0.062$ & 0.902 / 0.831 / 0.860 & 3.0 / 3.0 / 4.7 & \textbf{0.003} & 0.000\\
\bottomrule
\end{tabular}}
\end{table}

\paragraph{Results.} \Cref{tab:hybrid} shows that the hybrid model keeps the accuracy of the network: with hard connectivity, the Dice difference from the post-processed network on M\&Ms-1 is $-0.0002$ [$-0.0004$; $-0.0000$] (95\% CI; Wilcoxon $p=0.45$). It also removes violations of hard relations. On M\&Ms-1 the share of violating frames fell from 7.0\% (network) and 3.2\% (post-processing) to 0.3\% (McNemar $p=0.002$ against post-processing). By vendor, the network violated hard relations in 9.6\%, 7.1\%, 4.1\% and 6.0\% of frames, post-processing in 4.3\%, 3.2\%, 1.4\% and 4.0\%, and the hybrid in 0, 0, 0 and 2.0\%. The single remaining violation is one frame of vendor D in which no admissible initial labeling could be built (1 of 404 control frames); the method flags such frames as initialisation failures, and this frame also accounts for the larger standard deviation of the plain hybrid's Dice on M\&Ms-1. Largest-component post-processing removes extra components but cannot resolve contacts between classes, such as LV--RV, or cavities of accumulated regions. Training through the layer gave no measurable gain over training the same ensemble without it: the Dice difference on M\&Ms-1 was $-0.0003$ [$-0.0015$; $0.0009$] and the expected calibration error was 0.0199 versus 0.0201. The value of the hybrid therefore comes from the discrete stage.

\section{Discussion and limitations}
\label{sec:discussion}

The guarantees of the method concern the optimisation problem~\eqref{eq:problem}: a result is admissible, it is a stationary point of the energy, it is stable within a computable radius, and its distance to the optimum is certified by the gap. Whether the problem itself describes the anatomy correctly depends on the membership field and on the relation graph. With intensity-only fields on MRI, the method is consistent but inaccurate (\cref{sec:exp-conv}). With a network field, it preserves the network's accuracy and adds the guarantees (\cref{sec:exp-hybrid}).

Several limitations are visible in the experiments. On ACDC the relative duality gap remains large (0.18 after refinement), and the voxel bound is then uninformative. The local-polytope relaxation is tight only for special structures such as layered phantoms and binary submodular problems. Initialisation is heuristic outside tree-shaped and layered graphs, and it failed in one of 404 hybrid control frames. The multilevel scheme accelerates the method only when the single-level run is dominated by component recounts or many passes, and was slower for a classifier-like field. Parallel speed-up is limited by the sequential phase when non-local terms make most voxels candidates. Admissible labelings need not be connected by single-voxel admissible moves: knotted and unknotted digital tori are both admissible when connectivity, absence of cavities and one tunnel are required~\cite{pylov_cn_graph}. The method therefore explores only the component of $\LA$ that contains $u^{(0)}$. Finally, the comparison in \cref{sec:exp-hybrid} uses a moderate 2D U-Net ensemble on cardiac MRI only. The same analysis for stronger networks such as nnU-Net~\cite{isensee2021nnunet} and for other organs and modalities is left for a separate report.

The same construction extends to a spatio-temporal model of the cardiac cycle with temporal consistency constraints (the product of the spatial and phase graphs remains eight-colourable for any number of phases)~\cite{sw_4d}, to analytical error bounds for ventricular volumes and ejection fraction under correlated boundary displacement~\cite{pylov_cn_uncert,sw_ef}, to label-free parameter self-calibration that is equivariant under affine intensity changes~\cite{pylov_dgtu_calib,sw_calib}, and to failure detection from relation and topology features with a certified suboptimality index~\cite{pylov_it_fail,sw_fail}. These results will be presented in English separately.

\section{Conclusion}

We have described an operator--graph model of multi-class segmentation in which relations between anatomical structures and topological requirements define the admissible class of solutions, together with a relaxation method that never leaves this class and comes with descent, termination, stationarity, stability and optimality-gap guarantees. The method has an exact multilevel variant, a deterministic parallel variant and a hybrid neural form. On open cardiac, renal and synthetic data, the properties stated in the theorems held in every test case. In the hybrid model on 344 multi-vendor MRI frames, violations of hard anatomical relations became rare (0.3\% versus 3.2--7.0\%) and accuracy was unchanged.

\section*{Code and data availability}
The code of all experiments, configuration files and the reference result files from which the numbers in \cref{sec:exp} were taken (except those quoted with a citation of a companion paper) are available at \url{https://github.com/PylovPetr/og-segmentation}. ACDC, M\&Ms-1, MM-WHS and KiTS21 are publicly available from their providers and are not redistributed. The implementations of the components described here are registered as computer programs in the Russian Federation: description and verification of relation graphs~\cite{sw_graph}, admissibility checking~\cite{sw_topo}, multi-class operator--graph segmentation~\cite{sw_ogs}, verification of the special cases and stability bounds of the functional~\cite{sw_special}, relaxation with convergence control and optimality estimates~\cite{sw_relax}, the multilevel scheme~\cite{sw_ml}, the colouring-based parallel scheme for graphics processors~\cite{sw_par}, the differentiable relaxation layer~\cite{sw_layer} and reproducible logging of processing pipelines~\cite{sw_repro}.

\section*{Acknowledgements}
The author thanks his scientific consultant, Prof.\ A.~G.~Pimonov, and A.~V.~Protodyakonov for discussions and for checking the computations in the companion papers.

\section*{Use of generative AI}
A large language model was used to help translate the English text of this paper and to prepare the code repository for publication. The author takes full responsibility for the content. All reported numerical results were taken from the experiment output files or from the cited companion papers, and all references were verified by the author.

\bibliographystyle{unsrtnat}
\bibliography{references}

\end{document}